\documentclass[letterpaper]{article} 
\ifdefined\aaaianonymous
    \usepackage[submission]{aaai2027}  
\else
    \usepackage{aaai2027}
\fi
\usepackage[hyphens]{url}  
\usepackage{graphicx} 
\usepackage{natbib}  
\usepackage{caption} 
\usepackage{amsmath}
\usepackage{amssymb}
\usepackage{booktabs}
\usepackage{colortbl}
\usepackage{multirow}
\usepackage{enumitem}
\definecolor{oursrow}{RGB}{234,242,252}
\newcommand{\oursrow}{\rowcolor{oursrow}}
\newcolumntype{G}[1]{>{\hspace{#1}}r}
\newcommand{\oursbottomrule}{\specialrule{\heavyrulewidth}{0pt}{\belowbottomsep}}
\newcommand{\na}{\multicolumn{1}{c}{--}}
\newcommand{\yr}[1]{~{\scriptsize(#1)}}
\usepackage{array}
\newcommand{\tabrules}{\setlength{\aboverulesep}{0.3ex}\setlength{\belowrulesep}{0.5ex}\renewcommand{\arraystretch}{1.08}}

\newcommand{\MatchedSix}{2.01}
\newcommand{\MatchedTwelve}{2.96}
\newcommand{\MatchedEighteen}{3.78}
\newcommand{\MatchedTwentyFour}{4.55}
\newcommand{\MatchedMean}{3.33}

\providecommand{\LabelTestSamples}{2242}
\providecommand{\LabelTestVmaxTwentyFour}{1665}
\providecommand{\LabelTestRMWTwentyFour}{1663}
\providecommand{\LabelTestRThirtyFourTwentyFour}{1289}
\providecommand{\LabelTestRThirtyFourFourQuadrantTwentyFour}{1041}

\providecommand{\LabelTestBasinEPSamples}{868}

\providecommand{\LabelTestBasinWPSamples}{1374}

\providecommand{\ComputeCylindricalAttentionPairsMillions}{0.126}
\providecommand{\ComputeCylindricalParametersMillions}{4.530}

\providecommand{\ComputeVanillaAttentionPairsMillions}{7.225}

\providecommand{\DeepAMBestCompetingMeanReductionPercent}{7.5}
\providecommand{\DeepAMBestCompetingTwelveHReductionPercent}{15.1}

\providecommand{\DeepAMMeanRMWReductionPercent}{44.3}
\providecommand{\DeepAMMeanRThirtyFourReductionPercent}{16.6}
\providecommand{\DeepAMvsIFSMeanVmaxReductionPercent}{66.5}
\providecommand{\DeepAMvsIFSMeanRMWReductionPercent}{69.9}
\providecommand{\DeepAMvsIFSMeanRThirtyFourReductionPercent}{6.5}

\providecommand{\TableOneFengWuEighteenHVmax}{14.18}
\providecommand{\TableOneFengWuMeanVmax}{13.73}

\providecommand{\TableOneFengWuSixHRMWMAEKm}{44.72}
\providecommand{\TableOneFengWuTwelveHRMWMAEKm}{47.86}
\providecommand{\TableOneFengWuEighteenHRMWMAEKm}{52.18}
\providecommand{\TableOneFengWuTwentyFourHRMWMAEKm}{55.63}
\providecommand{\TableOneFengWuMeanRMWMAEKm}{50.10}
\providecommand{\TableOneFengWuSixHRThreeFourMAEKm}{84.36}
\providecommand{\TableOneFengWuTwelveHRThreeFourMAEKm}{94.28}
\providecommand{\TableOneFengWuEighteenHRThreeFourMAEKm}{104.62}
\providecommand{\TableOneFengWuTwentyFourHRThreeFourMAEKm}{114.37}
\providecommand{\TableOneFengWuMeanRThreeFourMAEKm}{99.41}
\providecommand{\TableOneFengWuSixHVmax}{12.63}
\providecommand{\TableOneFengWuTwelveHVmax}{13.37}
\providecommand{\TableOneFengWuTwentyFourHVmax}{14.73}
\providecommand{\TableOneDeepAMEighteenHVmax}{3.12}
\providecommand{\TableOneDeepAMMeanVmax}{2.83}
\providecommand{\TableOneDeepAMSixHVmax}{1.79}
\providecommand{\TableOneDeepAMTwelveHVmax}{2.31}
\providecommand{\TableOneDeepAMTwentyFourHVmax}{4.08}
\providecommand{\TableOneDeepAMSixHRMWMAEKm}{20.22}
\providecommand{\TableOneDeepAMTwelveHRMWMAEKm}{19.90}
\providecommand{\TableOneDeepAMEighteenHRMWMAEKm}{20.34}
\providecommand{\TableOneDeepAMTwentyFourHRMWMAEKm}{20.98}
\providecommand{\TableOneDeepAMMeanRMWMAEKm}{20.36}
\providecommand{\TableOneDeepAMSixHRThreeFourMAEKm}{61.12}
\providecommand{\TableOneDeepAMTwelveHRThreeFourMAEKm}{60.21}
\providecommand{\TableOneDeepAMEighteenHRThreeFourMAEKm}{61.57}
\providecommand{\TableOneDeepAMTwentyFourHRThreeFourMAEKm}{63.00}
\providecommand{\TableOneDeepAMMeanRThreeFourMAEKm}{61.48}

\providecommand{\TableOneTransformerSixHRMWMAEKm}{36.91}
\providecommand{\TableOneTransformerTwelveHRMWMAEKm}{35.80}
\providecommand{\TableOneTransformerEighteenHRMWMAEKm}{36.13}
\providecommand{\TableOneTransformerTwentyFourHRMWMAEKm}{37.38}
\providecommand{\TableOneTransformerMeanRMWMAEKm}{36.56}
\providecommand{\TableOneTransformerSixHRThreeFourMAEKm}{70.89}
\providecommand{\TableOneTransformerTwelveHRThreeFourMAEKm}{71.87}
\providecommand{\TableOneTransformerEighteenHRThreeFourMAEKm}{74.71}
\providecommand{\TableOneTransformerTwentyFourHRThreeFourMAEKm}{77.48}
\providecommand{\TableOneTransformerMeanRThreeFourMAEKm}{73.74}
\providecommand{\TableOneGraphCastEighteenHVmax}{13.61}
\providecommand{\TableOneGraphCastMeanVmax}{13.10}

\providecommand{\TableOneGraphCastSixHRMWMAEKm}{39.18}
\providecommand{\TableOneGraphCastTwelveHRMWMAEKm}{43.29}
\providecommand{\TableOneGraphCastEighteenHRMWMAEKm}{46.83}
\providecommand{\TableOneGraphCastTwentyFourHRMWMAEKm}{51.24}
\providecommand{\TableOneGraphCastMeanRMWMAEKm}{45.14}
\providecommand{\TableOneGraphCastSixHRThreeFourMAEKm}{74.81}
\providecommand{\TableOneGraphCastTwelveHRThreeFourMAEKm}{83.76}
\providecommand{\TableOneGraphCastEighteenHRThreeFourMAEKm}{93.84}
\providecommand{\TableOneGraphCastTwentyFourHRThreeFourMAEKm}{103.92}
\providecommand{\TableOneGraphCastMeanRThreeFourMAEKm}{89.08}
\providecommand{\TableOneGraphCastSixHVmax}{11.84}
\providecommand{\TableOneGraphCastTwelveHVmax}{12.69}
\providecommand{\TableOneGraphCastTwentyFourHVmax}{14.26}
\providecommand{\TableOneMSCAREighteenHVmax}{3.56}
\providecommand{\TableOneMSCARMeanVmax}{3.06}
\providecommand{\TableOneMSCARSixHVmax}{1.64}
\providecommand{\TableOneMSCARTwelveHVmax}{2.72}
\providecommand{\TableOneMSCARTwentyFourHVmax}{4.30}
\providecommand{\TableOnePanguEighteenHVmax}{14.12}
\providecommand{\TableOnePanguMeanVmax}{13.89}

\providecommand{\TableOnePanguSixHRMWMAEKm}{48.37}
\providecommand{\TableOnePanguTwelveHRMWMAEKm}{52.41}
\providecommand{\TableOnePanguEighteenHRMWMAEKm}{56.74}
\providecommand{\TableOnePanguTwentyFourHRMWMAEKm}{61.82}
\providecommand{\TableOnePanguMeanRMWMAEKm}{54.84}
\providecommand{\TableOnePanguSixHRThreeFourMAEKm}{89.47}
\providecommand{\TableOnePanguTwelveHRThreeFourMAEKm}{99.31}
\providecommand{\TableOnePanguEighteenHRThreeFourMAEKm}{111.68}
\providecommand{\TableOnePanguTwentyFourHRThreeFourMAEKm}{124.26}
\providecommand{\TableOnePanguMeanRThreeFourMAEKm}{106.18}
\providecommand{\TableOnePanguSixHVmax}{13.18}
\providecommand{\TableOnePanguTwelveHVmax}{13.82}
\providecommand{\TableOnePanguTwentyFourHVmax}{14.43}
\providecommand{\TableOneVQLTIEighteenHVmax}{2.77}
\providecommand{\TableOneVQLTIMeanVmax}{3.23}
\providecommand{\TableOneVQLTISixHVmax}{2.56}
\providecommand{\TableOneVQLTITwelveHVmax}{3.14}
\providecommand{\TableOneVQLTITwentyFourHVmax}{4.45}

\title{DeepAM: Tropical Cyclone Intensity Forecasting via Storm-Centered Angular-Momentum Field Learning}
\author{
    Xiaoning Yu,
    Lei Liu\corresponding,
    Jiahui Huang,
    Wuyang Zhang,
    Tengyuan Liu,
    Bin Li
}
\affiliations{
    University of Science and Technology of China, Hefei, China\\
    xiaoningyu@mail.ustc.edu.cn, liulei13@ustc.edu.cn
}

\begin{document}
\maketitle

\begin{abstract}
Data-driven weather models typically predict atmospheric variables on fixed grids, and data-driven tropical cyclone (TC) models regress storm attributes directly. Each formulation carries a representation limitation. The fixed grid discards the cylindrical geometry that organizes a translating vortex, so the storm's structural inductive bias cannot be exploited, and the directly regressed targets share no common physical state, so their forecasts can be mutually inconsistent. We introduce DeepAM, a physics-structured learning framework that, to our knowledge, is the first to reformulate 6--24 h TC prediction as the evolution of a storm-centered angular-momentum field. DeepAM couples structured transport with learned residual dynamics to update this field and derives all intensity and structure targets from the same evolving state, which incorporates storm asymmetry directly and guarantees consistency across the predicted targets. At the 12 h lead, DeepAM reduces the intensity MAE by \DeepAMBestCompetingTwelveHReductionPercent\% relative to the strongest competing learning method, while its four-lead mean RMW MAE and mean $R_{34}$ MAE decrease by \DeepAMMeanRMWReductionPercent\% and \DeepAMMeanRThirtyFourReductionPercent\%. These results show that learning in a physics-grounded state space is an effective route to mutually consistent TC intensity and structure prediction.
\end{abstract}

\begin{links}
    \link{Code}{https://github.com/USTC-AI4EEE/DeepAM}
\end{links}

\section{Introduction}

Tropical cyclone (TC) intensity can change drastically within a single day, so accurate 6--24 h forecasts underpin warnings and emergency response. Traditional numerical weather prediction integrates large systems of atmospheric equations at supercomputing cost. Data-driven weather models that run at a fraction of that cost on GPUs have advanced rapidly. These include global atmospheric foundation models such as Pangu-Weather, GraphCast, FuXi, FengWu, and AIFS~\cite{bi2023pangu,lam2023graphcast,chen2023fuxi,chen2025operational,lang2024aifs}, as well as TC-specific models~\cite{wang2025mscar,wang2025vqlti,liu2026physdiff,liu2026stdep,yu2026stormdesk}. Both families, however, leave the storm itself outside the learned representation. Global models treat atmospheric fields much like images on a fixed grid, while TC-specific models regress scalar cyclone attributes without evolving the physical state behind them.

Existing data-driven TC forecasting therefore faces two representation gaps. \textbf{(1) Storm-centered representation of a moving vortex.} Global models predict Earth-relative variables on fixed grids or meshes, while a TC is a translating and rotating vortex organized along the radial, vertical, and periodic-azimuth directions. A fixed-grid representation breaks this intrinsic cylindrical geometry, so the vortex's structural inductive bias goes unused and the network must relearn rotation-organized structure at every storm position. \textbf{(2) Unified prediction of intensity and wind structure.} TC-specific models mostly forecast maximum wind speed ($V_{\max}$) alone, and extending them to the radius of maximum wind (RMW) and quadrant-specific 17.5 m/s wind radii ($R_{34}$) adds separate scalar prediction heads. No shared state ties these heads to one physically coherent wind field, so they can issue contradictory forecasts of the same storm, the output-inconsistency problem of multi-task learning.

\begin{figure*}[t]
\centering
\includegraphics[width=\textwidth]{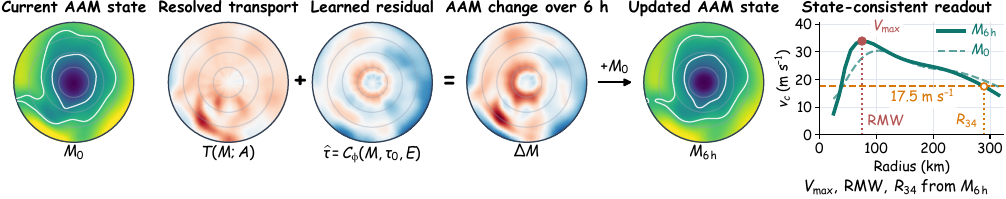}
\caption{One 6\,h angular-momentum update in DeepAM. From the ERA5-derived initial state $M_0$, explicit advection and a learned residual advance the AAM field to $M_{6\,\mathrm{h}}$, and all targets are diagnosed from the shared evolved field. In the readout panel the solid and dashed curves are the tangential-wind profiles diagnosed from $M_{6\,\mathrm{h}}$ and $M_0$. The fields show Typhoon Vamco initialized at 0000 UTC 11 November 2020.}
\label{fig:physics}
\end{figure*}

To address these problems, we introduce DeepAM, a physics-structured framework that reformulates 6--24 h TC intensity and structure forecasting as the evolution of a storm-centered absolute angular-momentum (AAM) field in a moving cylindrical coordinate system. DeepAM advances only the AAM state. An explicit advection term redistributes angular momentum, a cylindrical Transformer estimates the effective residual from the state and the forecast environment, and DeepAM diagnoses $V_{\max}$, RMW, and quadrant-specific $R_{34}$ from the single evolved field. \textbf{Figure~\ref{fig:physics}} summarizes this framework.

In summary, our main contributions are as follows.
\begin{enumerate}
    \item We propose a representation-learning paradigm in a physical state space, recasting TC forecasting as the evolution of a storm-centered angular-momentum field in a moving cylindrical frame, so that intensity and structure outputs are consistent by construction.
    \item We design a physics--neural hybrid that couples an explicit transport operator with a cylindrical decomposed-attention Transformer, so the governing dynamics stay explicit and the network learns only the compact residual.
    \item We validate DeepAM on decades of real-world TCs, where it surpasses the strongest existing methods in both intensity and structure, including under rapid intensity change.
\end{enumerate}

\section{Related Work}

\textbf{TC forecasting.} Traditional TC forecasting relies on numerical models that integrate the atmospheric primitive equations at substantial computational cost~\cite{alaka2024hwrf,wang2024hafsphysics}. TC-specific data-driven methods map historical cyclone attributes and key environmental factors to future intensity~\cite{liu2026physdiff,liu2026stdep}, a setting close to time-series forecasting~\cite{yu2025stnet}. Hurricast combines spatial and tabular predictors, MSCAR models causal autoregressive intensity evolution, and VQLTI constrains discrete intensity latent variables with potential intensity for forecasting~\cite{boussioux2022hurricast,wang2025mscar,wang2025vqlti}. The potential intensity enters through cross-attention with the latent variables, so the physical constraint is soft and learned rather than a property of the state space itself. These methods encode spatio-temporal predictors and regress scalar attributes without explicit physical constraints, so attributes added through further heads carry no consistency guarantee.

\textbf{Global weather forecasting.} Global neural weather models built on Fourier, Transformer, and diffusion architectures include FourCastNet, Pangu-Weather, FengWu, and GenCast~\cite{pathak2022fourcastnet,bi2023pangu,chen2025operational,price2025gencast}. Optimized for global forecast skill, these models substantially underestimate TC intensity~\cite{demaria2025evaluation}. Beyond these foundation models, ClimODE, NeuralGCM, and DeepPrim introduce continuous transport, learned parameterizations, or primitive-equation structure~\cite{verma2024climode,kochkov2024neuralgcm,chen2026deepprim}, demonstrating the value of equation-level inductive bias. DeepAM carries this principle to tropical cyclones by evolving the TC circulation directly in a storm-centered frame.

\section{Methodology}

\subsection{Problem Definition and Framework Overview}

Let $t_0$ denote the forecast initialization time. DeepAM addresses joint 6--24\,h TC intensity and structure forecasting with lead times $\mathcal{D}=\{6,12,18,24\}$\,h. The model receives ERA5 analysis fields available up to $t_0$ and GraphCast forecast fields initialized at $t_0$, and at inference uses no ERA5 or IBTrACS data from after $t_0$. At each lead $\Delta\in\mathcal{D}$, DeepAM evolves a storm-centered angular-momentum state $M$ and diagnoses every target from the evolved state,
\begin{equation}
M_\Delta=\mathcal{F}_\phi\bigl(M_0,M_{-6};A(t),E(t)\bigr),\quad
\mathbf{y}_\Delta=\mathcal{R}(M_\Delta),
\label{eq:task}
\end{equation}
where $M_{-6},M_0\in\mathbb{R}^{48\times64\times7}$ are the two ERA5-derived initial states on the cylindrical grid defined below, $A(t)$ is the prescribed forecast kinematics, $E(t)$ is the environmental input, $\mathcal{F}_\phi$ is the physics--neural evolution operator, and the state-consistent readout $\mathcal{R}$ returns $\mathbf{y}_\Delta$, the scalar $V_{\max}$ and RMW together with quadrant radii $\mathbf{R}_{34}\in\mathbb{R}^{4}$. $M$ is the only prognostic variable, while $A(t)$ and $E(t)$ are external conditions provided by the foundation-model forecast.

\begin{figure*}[t]
\centering
\includegraphics[width=\textwidth]{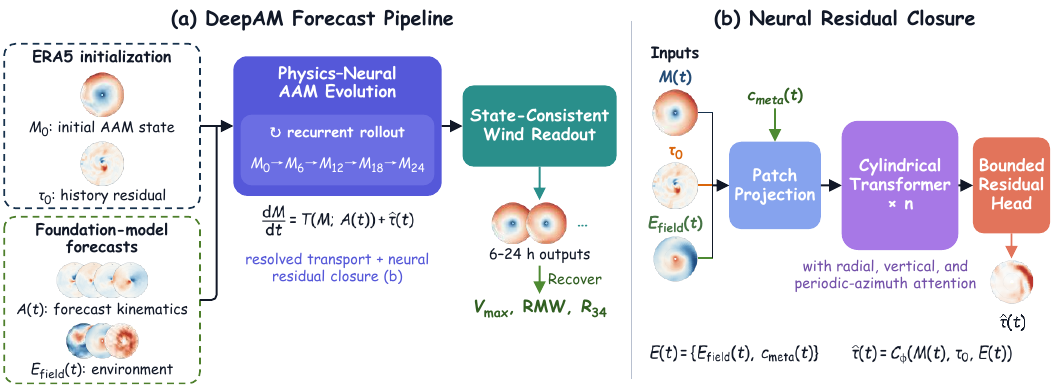}
\caption{Architecture of DeepAM. (a) ERA5 initializes the AAM state $M_0$ and the fixed history residual $\tau_0$, while foundation-model forecasts provide the kinematics $A(t)$ for resolved transport and the environmental input $E(t)$ for the neural residual closure. DeepAM recurrently advances only $M(t)$ and applies a state-consistent wind readout to obtain 6--24 h $V_{\max}$, RMW, and $R_{34}$ forecasts. (b) The neural residual closure projects $M(t)$, $\tau_0$, forecast environmental fields, and sample metadata into cylindrical tokens. Stacked Transformer blocks with radial, vertical, and periodic-azimuth attention, followed by a bounded residual head, predict the local effective residual tendency $\widehat{\tau}(t)$.}
\label{fig:architecture}
\end{figure*}

\textbf{Figure~\ref{fig:architecture}} summarizes the pipeline. At every step an explicit transport operator redistributes angular momentum along the forecast kinematics, a cylindrical Transformer closure estimates the unresolved residual from the current state and the environment, their sum advances $M(t)$, and the readout reconstructs one 10 m wind field from which all targets are diagnosed.

\textbf{Model inputs.} The model receives three categories of inputs. (i)~ERA5 at $t_{-6}=t_0-6$\,h and $t_0$ provides the two initial states $M_{-6}$ and $M_0$, constructed by transforming Earth-relative winds into storm-relative cylindrical velocities and applying the cyclone-signed AAM definition of Eq.~\eqref{eq:aam}. (ii)~At each lead, global forecast winds interpolated onto the cylindrical grid yield advection velocities $A_k=(q_r^{\rm adv},q_\lambda^{\rm adv},\omega^{\rm adv})\in\mathbb{R}^{3\times48\times64\times7}$, which enter the explicit transport operator. (iii)~19 spatial channels of winds, thermodynamics, MSLP, an SST proxy, divergence, pressure velocity, and geopotential, together with 24 storm-context channels covering intensity history, $t_0$ best-track structure (RMW, $R_{34}$, and the tangential-wind profile they imply), shear, location, season, translation, and basin, compose the environmental input $E_k$.

\subsection{Storm-Centered Coordinates and AAM State}
\label{sec:aam}

\textbf{Moving cylindrical domain.} A rule-based tracker combining classical feature tracking and the MSLP-minimum procedure~\cite{hodges1994tracking,hodges1995sphere,bi2023pangu} starts from the $t_0$ center and follows the GraphCast fields to extract a center sequence $\mathbf{x}_0,\mathbf{x}_6,\ldots,\mathbf{x}_{24}$, with center translation velocities $\mathbf{C}_k=\dot{\mathbf{x}}_k$ obtained by finite differencing. The center sequence defines a moving cylindrical domain $(r,\lambda,p)$ discretized into 48 radial cells spanning 20--500\,km, 64 periodic azimuthal cells with $\lambda$ increasing clockwise from north, and 7 vertical levels (10\,m, 925, 850, 700, 500, 300, 200\,hPa), so every angular-momentum state is a field $M\in\mathbb{R}^{48\times64\times7}$. This geometry follows how a TC is organized, along radius, height, and periodic azimuth about its own moving center, so the model receives this structural prior directly rather than relearning it at every storm position on a fixed grid.

\textbf{Cyclone-signed AAM state.} The prognostic field is a cyclone-signed absolute angular momentum (AAM). Let $f_0$ be the Coriolis parameter at the initial center, fixed over the 24 h $f$-plane integration, and let $\mathbf q=\mathbf u-\mathbf C$ be the wind relative to the center motion $\mathbf C$. With $q_\lambda$ taken along increasing $\lambda$, the cyclone-positive tangential wind is $v_c=-\operatorname{sgn}(f_0)q_\lambda$, and the AAM state and its inverse relations are
\begin{equation}
\begin{aligned}
M&=r v_c+\frac{1}{2}|f_0|r^2,\\
v_c&=\frac{M}{r}-\frac{1}{2}|f_0|r,\\
q_\lambda^M&=-\operatorname{sgn}(f_0)v_c.
\end{aligned}
\label{eq:aam}
\end{equation}
This hemisphere-normalized convention preserves the usual AAM form while making cyclonic wind positive in both hemispheres. The first radial cell has finite radius, so Eq.~\eqref{eq:aam} is never evaluated at $r=0$. We evolve AAM rather than wind for two reasons. First, $M$ is materially conserved under axisymmetric frictionless flow, so most of its short-range change is resolvable transport and the remainder is a compact residual suited to learning. Second, this single scalar field determines the tangential wind everywhere through Eq.~\eqref{eq:aam}, tying every diagnosed target to one state.

\subsection{Explicit Physical Transport}

Applying the chain rule to the AAM scalar on the moving grid $(r,\lambda,p)$ gives
\begin{equation}
\left.\partial_t M\right|_{r,\lambda,p}
=-q_r\partial_r M-\frac{q_\lambda}{r}\partial_\lambda M
-\omega\partial_p M+\tau_{\rm eff}.
\label{eq:moving-budget}
\end{equation}
In the continuous equation, $q_r$, $q_\lambda$, and $\omega=Dp/Dt$ are storm-relative material velocities, and $\tau_{\rm eff}$ is an effective closure for unresolved and imperfectly represented tendencies. At each forecast time, the tracked centers transform the fixed-grid forecast winds into the prescribed kinematic triplet $A(t)=(q_r^{\rm adv},q_\lambda^{\rm adv},\omega^{\rm adv})$, which defines the trajectories along which the AAM field is transported. The tangential velocity $q_\lambda^M$ reconstructed from Eq.~\eqref{eq:aam} does not drive transport and serves only the state-consistent wind readout. The implemented explicit transport is
\begin{equation}
\begin{aligned}
\mathcal{T}(M;\mathbf{q}^{\rm adv},\omega^{\rm adv})
&=-q_r^{\rm adv}\partial_r M-\frac{q_\lambda^{\rm adv}}{r}\partial_\lambda M\\
&\phantom{={}}-\omega^{\rm adv}\partial_p M,\\
\partial_t M&=\mathcal{T}\bigl(M;A(t)\bigr)+\tau_{\rm eff}.
\end{aligned}
\label{eq:transport}
\end{equation}
We discretize this transport in pressure coordinates with periodic azimuth. Because this advective redistribution is analytically available from the forecast winds, DeepAM computes it exactly rather than spending network capacity to approximate it.

\subsection{Cylindrical Transformer Residual Closure}

ERA5 provides $M_{-6}$, $M_0$, and the 0 h kinematics $A_0^{\rm ERA5}$, which define the history residual
\begin{equation}
\tau_0=\frac{M_0-M_{-6}}{6\,\mathrm{h}}
-\mathcal{T}(M_0;A_0^{\rm ERA5}).
\label{eq:tau0}
\end{equation}
This residual uses only data available at $t_0$, is expressed in the storm-relative frame of the forecast-derived center motion, and stays fixed throughout the forecast. The governing model is
\begin{equation}
\frac{\partial M}{\partial t}
=\mathcal{T}\bigl(M;A(t)\bigr)
+\mathcal{C}_\phi\bigl(M,\tau_0,E(t)\bigr),
\label{eq:rolling}
\end{equation}
which at outer step $k$ reads
\begin{equation}
T_k=\mathcal{T}(M_k;A_k),\qquad
\widehat{\tau}_k=\mathcal{C}_\phi(M_k,\tau_0,E_k).
\label{eq:rolling-discrete}
\end{equation}
Here the prescribed kinematics $A_k$ enter only $\mathcal T$, and the environmental input $E_k=\{E_{{\rm field},k}\in\mathbb{R}^{19\times48\times64},\,c_{{\rm meta},k}\in\mathbb{R}^{24\times48}\}$ conditions only the learned closure, which is re-estimated at the midpoint of each 1 h outer interval. Within each interval, two 0.5 h Strang-split~\cite{strang1968splitting} substeps each apply a half residual update, semi-Lagrangian material-pressure transport~\cite{staniforth1991semilagrangian}, and a second half residual update, and the rollout returns states at 6, 12, 18, and 24 h.

The closure embeds $(M_k,\tau_0,E_k)$ with a $(2,4,1)$ 3D patch projection, producing a $24\times16\times7$ lattice of 192-dimensional tokens that six cylindrical Transformer blocks process. Each block builds on self-attention over patch tokens~\cite{vaswani2017attention,dosovitskiy2021vit} and applies radial, vertical, and periodic-azimuth attention in sequence ($r\rightarrow z\rightarrow\lambda$), followed by an MLP. This decomposition matches the anisotropy of the cylinder and reduces the attended token pairs from \ComputeVanillaAttentionPairsMillions{} to \ComputeCylindricalAttentionPairsMillions{} million per block. An output head restores the tokens to the full cylinder, where a per-level $\tanh$ bound estimated on the training split and a learned spatial sigmoid gate produce $\widehat{\tau}_k$, keeping every learned tendency within the envelope of historical tendencies and stabilizing the recursive rollout. Throughout, the Transformer learns only the effective residual tendency, never a separate wind field or scalar output, and the prescribed kinematics stay outside the network.

\subsection{State-Consistent Readout and Training Objective}

At 10 m, DeepAM reconstructs the Earth-relative wind
\begin{equation}
\mathbf u_{10}^{\rm earth}=q_r^{\rm adv}\mathbf e_r+q_\lambda^M\mathbf e_\lambda+\mathbf C.
\label{eq:earth-wind}
\end{equation}
This hybrid reconstruction is state-consistent: the radial component comes from the prescribed forecast forcing, the tangential component from the prognostic AAM state, and $\mathbf C$ restores Earth-relative motion, so all reported quantities derive from one wind field. $V_{\max}$ is the spatial maximum of $\|\mathbf u_{10}^{\rm earth}\|$, RMW is the radius of that maximum, and each $R_{34}$ is the outermost 17.5 m/s contour radius in its quadrant. Because the field is azimuth-resolved, it retains the asymmetric structure that independent output heads would discard.

Training minimizes a lead-weighted combination of field and target supervision,
\begin{equation}
\mathcal{L}=\sum_{\Delta\in\{6,12,18,24\}\,{\rm h}}
\alpha_\Delta\bigl(\lambda_M\,\mathcal{L}_{\rm field}
+\mathcal{L}_{\rm diag}\bigr),
\label{eq:loss}
\end{equation}
\begin{equation}
\mathcal{L}_{\rm diag}
=\lambda_V\,\mathcal{L}_{V_{\max}}
+\lambda_R\,\mathcal{L}_{\rm RMW}
+\lambda_{34}\,\mathcal{L}_{R_{34}}.
\label{eq:loss-diag}
\end{equation}
Here $\mathcal{L}_{\rm field}$ is the relative error of the predicted state against the ERA5-derived AAM field at lead $\Delta$, a training-only spatial supervision term, and the target terms are L1 losses on the best-track $V_{\max}$, RMW, and available quadrant $R_{34}$ labels. The lead weights $\alpha_\Delta$ and the loss weights are selected on the validation years.

\section{Experiments}

\begin{table*}[t]
\centering
\footnotesize
\setlength{\tabcolsep}{1.4pt}
\setlength{\aboverulesep}{0.25ex}\setlength{\belowrulesep}{0.45ex}
\renewcommand{\arraystretch}{1.0}
\begin{tabular}{@{}l rr G{1.7pt}rrrG{0.8pt} G{1.7pt}rrrG{0.8pt} G{1.7pt}rrrG{0.8pt}@{}}
\toprule
\multirow{2}{*}{\textbf{Method}}
& \textbf{Params} & \textbf{FLOPs}
& \multicolumn{5}{c}{\textbf{$\boldsymbol{V_{\max}}$ MAE (m/s)} $\downarrow$}
& \multicolumn{5}{c}{\textbf{RMW MAE (km)} $\downarrow$}
& \multicolumn{5}{c}{\textbf{$\boldsymbol{R_{34}}$ MAE (km)} $\downarrow$} \\
\cmidrule(l{3.6pt}r{1.6pt}){4-8}\cmidrule(l{3.6pt}r{1.6pt}){9-13}\cmidrule(l{3.6pt}){14-18}
& (M) & 6--24 h
& 6 h & 12 h & 18 h & 24 h & \textit{Avg.}
& 6 h & 12 h & 18 h & 24 h & \textit{Avg.}
& 6 h & 12 h & 18 h & 24 h & \textit{Avg.} \\
\midrule
ECMWF-IFS
& \na & \na
& 8.22 & 8.33 & 8.60 & 8.67 & 8.45
& 65.50 & 71.25 & 68.31 & 65.72 & 67.70
& \underline{63.47} & 66.45 & \underline{66.50} & \underline{66.54} & \underline{65.74} \\
\midrule
FengWu\yr{2025}
& 427.4 & 65.1\,T
& \TableOneFengWuSixHVmax & \TableOneFengWuTwelveHVmax & \TableOneFengWuEighteenHVmax & \TableOneFengWuTwentyFourHVmax & \TableOneFengWuMeanVmax
& \TableOneFengWuSixHRMWMAEKm & \TableOneFengWuTwelveHRMWMAEKm & \TableOneFengWuEighteenHRMWMAEKm & \TableOneFengWuTwentyFourHRMWMAEKm & \TableOneFengWuMeanRMWMAEKm
& \TableOneFengWuSixHRThreeFourMAEKm & \TableOneFengWuTwelveHRThreeFourMAEKm & \TableOneFengWuEighteenHRThreeFourMAEKm & \TableOneFengWuTwentyFourHRThreeFourMAEKm & \TableOneFengWuMeanRThreeFourMAEKm \\
GraphCast\yr{2023}
& 36.0 & 116.0\,T
& \TableOneGraphCastSixHVmax & \TableOneGraphCastTwelveHVmax & \TableOneGraphCastEighteenHVmax & \TableOneGraphCastTwentyFourHVmax & \TableOneGraphCastMeanVmax
& \TableOneGraphCastSixHRMWMAEKm & \TableOneGraphCastTwelveHRMWMAEKm & \TableOneGraphCastEighteenHRMWMAEKm & \TableOneGraphCastTwentyFourHRMWMAEKm & \TableOneGraphCastMeanRMWMAEKm
& \TableOneGraphCastSixHRThreeFourMAEKm & \TableOneGraphCastTwelveHRThreeFourMAEKm & \TableOneGraphCastEighteenHRThreeFourMAEKm & \TableOneGraphCastTwentyFourHRThreeFourMAEKm & \TableOneGraphCastMeanRThreeFourMAEKm \\
Pangu-Weather\yr{2023}
& 256.0 & 34.0\,T
& \TableOnePanguSixHVmax & \TableOnePanguTwelveHVmax & \TableOnePanguEighteenHVmax & \TableOnePanguTwentyFourHVmax & \TableOnePanguMeanVmax
& \TableOnePanguSixHRMWMAEKm & \TableOnePanguTwelveHRMWMAEKm & \TableOnePanguEighteenHRMWMAEKm & \TableOnePanguTwentyFourHRMWMAEKm & \TableOnePanguMeanRMWMAEKm
& \TableOnePanguSixHRThreeFourMAEKm & \TableOnePanguTwelveHRThreeFourMAEKm & \TableOnePanguEighteenHRThreeFourMAEKm & \TableOnePanguTwentyFourHRThreeFourMAEKm & \TableOnePanguMeanRThreeFourMAEKm \\
\midrule
MSCAR\yr{2025}
& 11.0 & 827.6\,G
& \textbf{\TableOneMSCARSixHVmax} & \underline{\TableOneMSCARTwelveHVmax} & \TableOneMSCAREighteenHVmax & \underline{\TableOneMSCARTwentyFourHVmax} & \underline{\TableOneMSCARMeanVmax}
& \na & \na & \na & \na & \na & \na & \na & \na & \na & \na \\
VQLTI\yr{2025}
& 35.3 & 55.6\,G
& \TableOneVQLTISixHVmax & \TableOneVQLTITwelveHVmax & \textbf{\TableOneVQLTIEighteenHVmax} & \TableOneVQLTITwentyFourHVmax & \TableOneVQLTIMeanVmax
& \na & \na & \na & \na & \na & \na & \na & \na & \na & \na \\
\midrule
Transformer$^{\dagger}$
& 3.0 & 49.3\,G
& 2.13 & 3.13 & 4.01 & 4.83 & 3.53
& 38.42 & 37.69 & 38.31 & 39.88 & 38.58
& 73.02 & 74.36 & 77.62 & 81.10 & 76.53 \\
Transformer$^{\ddagger}$
& 4.5 & 593.8\,G
& 3.78 & 3.09 & 3.93 & 4.52 & 3.83
& 87.35 & 91.33 & 93.40 & 96.16 & 92.06
& 87.87 & 92.95 & 98.70 & 106.58 & 96.52 \\
Transformer$^{\mathsection}$
& 4.5 & 593.5\,G
& 4.22 & 3.32 & 3.81 & 4.56 & 3.98
& 46.38 & 44.28 & 44.78 & 45.60 & 45.26
& 63.61 & \underline{64.37} & 69.13 & 74.53 & 67.91 \\
Transformer$^{*}$
& 4.5 & 593.9\,G
& \MatchedSix & \MatchedTwelve & \MatchedEighteen & \MatchedTwentyFour & \MatchedMean
& \underline{\TableOneTransformerSixHRMWMAEKm} & \underline{\TableOneTransformerTwelveHRMWMAEKm} & \underline{\TableOneTransformerEighteenHRMWMAEKm} & \underline{\TableOneTransformerTwentyFourHRMWMAEKm} & \underline{\TableOneTransformerMeanRMWMAEKm}
& \TableOneTransformerSixHRThreeFourMAEKm & \TableOneTransformerTwelveHRThreeFourMAEKm & \TableOneTransformerEighteenHRThreeFourMAEKm & \TableOneTransformerTwentyFourHRThreeFourMAEKm & \TableOneTransformerMeanRThreeFourMAEKm \\
\oursrow\textbf{DeepAM (Ours)}
& 4.5 & 594.0\,G
& \underline{\TableOneDeepAMSixHVmax} & \textbf{\TableOneDeepAMTwelveHVmax} & \underline{\TableOneDeepAMEighteenHVmax} & \textbf{\TableOneDeepAMTwentyFourHVmax} & \textbf{\TableOneDeepAMMeanVmax}
& \textbf{\TableOneDeepAMSixHRMWMAEKm} & \textbf{\TableOneDeepAMTwelveHRMWMAEKm} & \textbf{\TableOneDeepAMEighteenHRMWMAEKm} & \textbf{\TableOneDeepAMTwentyFourHRMWMAEKm} & \textbf{\TableOneDeepAMMeanRMWMAEKm}
& \textbf{\TableOneDeepAMSixHRThreeFourMAEKm} & \textbf{\TableOneDeepAMTwelveHRThreeFourMAEKm} & \textbf{\TableOneDeepAMEighteenHRThreeFourMAEKm} & \textbf{\TableOneDeepAMTwentyFourHRThreeFourMAEKm} & \textbf{\TableOneDeepAMMeanRThreeFourMAEKm} \\
\oursbottomrule
\end{tabular}
\caption{Intensity and structure errors across forecast leads; lower is better. \textbf{Bold} marks the best result and \underline{underline} the second best. \textit{Avg.}\ averages the four leads, and $R_{34}$ errors average the available quadrants at each lead. A dash marks an unavailable entry: ECMWF-IFS has no neural parameters, and MSCAR and VQLTI predict intensity only. Params are in millions, and FLOPs (G/T) cover all 6--24\,h forecasts; global models count the cost of generating global fields, whereas TC-specific entries count only the TC network. The Transformer rows share the DeepAM inputs and differ by one representation choice at a time. Transformer$^{\dagger}$ evolves no state and regresses $V_{\max}$, RMW, and $R_{34}$ through three output heads. The other three keep the recursive 1\,h rollout but drop the explicit transport operator: Transformer$^{\ddagger}$ advances a storm-relative wind state on a regular Cartesian $x$--$y$ grid over the same forecast centers, Transformer$^{\mathsection}$ advances the tangential wind on the storm-centered cylinder, and Transformer$^{*}$ advances the cyclone-signed AAM state on the same cylinder.}
\label{tab:baselines}
\end{table*}

\begin{figure*}[t]
\centering
\includegraphics[width=\textwidth]{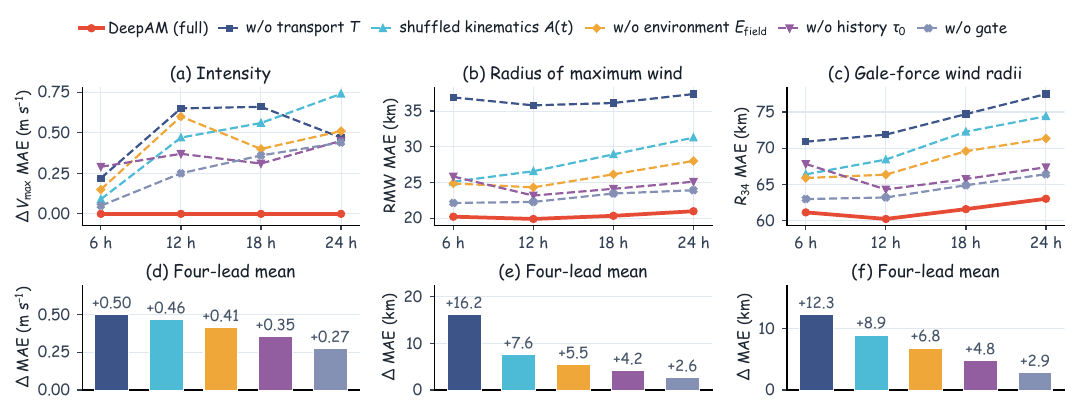}
\caption{Architecture ablation. Panels (a)--(c) trace each metric across forecast leads, (a) as intensity error relative to the full model; panels (d)--(f) show the four-lead mean degradation when each component is removed. The shuffled-kinematics variant randomly permutes the velocity fields instead of removing them, and the transport ablation is identical to Transformer$^{*}$ in Table~\ref{tab:baselines}. Every component contributes at every lead, and the explicit transport operator carries the largest mean share of the gain.}
\label{fig:ablation}
\end{figure*}

\subsection{Experimental Setup}

\textbf{Data and protocol.} IBTrACS supplies best-track labels from its \texttt{USA\_WIND}, \texttt{USA\_RMW}, and \texttt{USA\_R34} columns~\cite{knapp2010ibtracs}, ERA5 supplies the analysis-initialized state and the training-only spatial supervision term~\cite{hersbach2020era5}, and GraphCast supplies forecast-time forcing. The chronological split draws training initializations from 1980--2017, validation initializations from 2018--2019 used for all model selection, and a fixed held-out test set from 2020--2022 covering the Western and Eastern North Pacific. Every compared method uses the same forecast-derived centers and target times.

\textbf{Baselines and metrics.} Table~\ref{tab:baselines} includes ECMWF-IFS, three global data-driven weather models, two TC-specific learning models, and four same-input Transformer variants defined in its caption, and lists each neural system's parameter count and 6--24 h compute. ECMWF-IFS is the 0.25\textdegree{} deterministic forecast of the numerical Integrated Forecasting System~\cite{ecmwf2021ifs}. We report the MAE of $V_{\max}$, RMW, and quadrant $R_{34}$ at each of the four leads.

\textbf{Implementation.} DeepAM is implemented in PyTorch~\cite{paszke2019pytorch} and trained on a single NVIDIA RTX PRO 6000 Blackwell GPU using AdamW~\cite{loshchilov2019adamw} with a learning rate of $10^{-5}$, a weight decay of $10^{-5}$, and a batch size of 6, for at most 50 epochs under validation-based early stopping. The residual closure holds \ComputeCylindricalParametersMillions{} million parameters and costs 24.75 GFLOPs per evaluation, so a full 24 h forecast totals 594.0 GFLOPs and adds about 0.09 s per case once the GraphCast forcing fields are available.

\subsection{Main Results}

\textbf{Table~\ref{tab:baselines}} reports the full comparison. DeepAM attains the lowest intensity error at 12 and 24~h and the second-lowest at 6 and 18~h. Its four-lead mean of \TableOneDeepAMMeanVmax{}~m/s is the best, \DeepAMBestCompetingMeanReductionPercent\% below the strongest competing method, and its 12~h error is \DeepAMBestCompetingTwelveHReductionPercent\% lower. Structure gains are larger. Relative to Transformer$^{*}$, the strongest learned alternative on intensity and RMW, the four-lead mean RMW error drops by \DeepAMMeanRMWReductionPercent\% and the mean $R_{34}$ error by \DeepAMMeanRThirtyFourReductionPercent\%. Relative to the numerical forecast ECMWF-IFS, DeepAM reduces the mean intensity error by \DeepAMvsIFSMeanVmaxReductionPercent\%, the mean RMW error by \DeepAMvsIFSMeanRMWReductionPercent\%, and the mean $R_{34}$ error by \DeepAMvsIFSMeanRThirtyFourReductionPercent\%. Forecast fields from global data-driven models remain several times less accurate in intensity, because a coarse Earth-relative grid damps the inner core and a globally averaged objective weakens extremes.

Table~\ref{tab:baselines} also contrasts this accuracy with model complexity. DeepAM uses 4.5M parameters, 59\% and 87\% fewer than MSCAR and VQLTI, and its 594.0 GFLOPs for a full 24 h forecast undercut MSCAR by 28\%. Transformer$^{\dagger}$ spends 92\% fewer FLOPs yet trails on every metric, whereas Transformer$^{*}$ matches DeepAM in both backbone and rollout cost, so its remaining gap isolates the value of explicit transport rather than capacity or compute. The GraphCast forcing shared with the Transformer variants costs 116.0 TFLOPs for the 6--24~h fields, and DeepAM adds roughly 0.5\% on top.

\subsection{Representation Ablation}

The Transformer rows of Table~\ref{tab:baselines} test whether the storm-centered cylinder and the momentum state help separately or only together. Transformer$^{\dagger}$ sets the direct-regression reference. Advancing a wind state on a regular Cartesian grid in Transformer$^{\ddagger}$ falls behind it on every four-lead mean, so recursion alone buys nothing. Moving the wind state onto the cylinder in Transformer$^{\mathsection}$ halves the mean RMW error and cuts the mean $R_{34}$ error by 30\%, yet still trails the reference on intensity and RMW. Exchanging the tangential wind for cyclone-signed AAM in Transformer$^{*}$ overtakes the reference on every metric, with a further 16\% intensity and 19\% RMW reduction, and this conserved state admits closed-form advection. Switching on explicit transport completes DeepAM, which surpasses every variant, so each choice adds to the gain.

\subsection{Architecture Ablation}

\textbf{Figure~\ref{fig:ablation}} disables one design component at a time under identical inputs, and the components matter at different leads. Withholding $\tau_0$ produces the largest short-range intensity degradation, because the initial tendency is most valuable at the first step, and other components overtake it at longer leads. Replacing $A(t)$ with shuffled fields yields a growing degradation that becomes the largest intensity error at 24 h, because the benefit of physically meaningful velocities compounds over the forecast horizon. Removing $\mathcal{T}$, which reduces DeepAM to Transformer$^{*}$, raises the mean intensity error by about 18\% and the mean RMW error by about 80\%, so the largest single share of the mean gain comes from resolving advective redistribution explicitly. Withholding $E_{\rm field}$ incurs a mid-sized penalty on every metric, and disabling the output gate yields the smallest degradation across all metrics.

Separating the two supervision sources of Eq.~\eqref{eq:loss} confirms that both are needed. Training with $\mathcal{L}_{\rm diag}$ alone stays competitive on intensity at a 2.96 m/s mean yet cedes a consistent margin on every structure metric, because sparse scalar labels leave the spatial field underconstrained. Training with $\mathcal{L}_{\rm field}$ alone more than doubles the intensity error to 6.71 m/s, since the reanalysis systematically damps the inner core. The joint objective resolves this tension at 2.83 m/s with the best structure scores, letting the coarse field prior shape spatial structure while the best-track labels anchor amplitude and size.

\begin{figure}[t]
\centering
\includegraphics[width=\columnwidth]{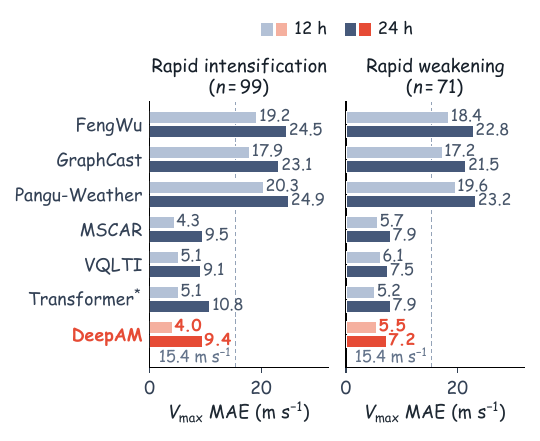}
\caption{Intensity errors under rapid intensity change on the test set. Bars give the $V_{\max}$ MAE of each method at 12 and 24 h, and the dashed line marks the 15.4 m/s change that defines both events.}
\label{fig:ri}
\end{figure}

\subsection{Rapid Intensity Change}

Rapid intensification (RI) and rapid weakening (RW), defined as a best-track intensity change of at least 15.4 m/s within 24 h, are the most consequential and hardest regimes for operational guidance~\cite{kaplan2003ri,demaria2010rii}. \textbf{Figure~\ref{fig:ri}} compares the global, TC-specific, and Transformer$^{*}$ forecasts on both subsets. DeepAM lowers the 12 h RI error by about 8\% relative to the strongest competing method and attains the lowest error averaged over 12 and 24 h on both subsets. The global forecasts fall in a different error range, 26\% to 47\% above the 15.4 m/s event threshold, and DeepAM's error is about two-thirds lower than the best of them. DeepAM therefore keeps its lead where the inner core reorganizes, which is the regime the storm-centered state is built for.

Casting the 24 h forecasts as binary RI alerts measures their operational value. \textbf{Table~\ref{tab:ri-detection}} shows that DeepAM attains the highest probability of detection (POD), the lowest false-alarm ratio (FAR), and a critical success index (CSI) about 16\% above the next best method, while matching the best ranking quality measured by AUROC.

\begin{table}[t]
\centering
\small
\setlength{\tabcolsep}{6.2pt}
\setlength{\aboverulesep}{0.25ex}\setlength{\belowrulesep}{0.45ex}
\renewcommand{\arraystretch}{1.0}
\begin{tabular}{@{}lcccc@{}}
\toprule
\textbf{Method} & \textbf{POD} $\uparrow$ & \textbf{FAR} $\downarrow$ & \textbf{CSI} $\uparrow$ & \textbf{AUROC} $\uparrow$ \\
\midrule
FengWu & 0.030 & 0.800 & 0.027 & 0.512 \\
GraphCast & 0.051 & 0.737 & 0.044 & 0.523 \\
Pangu-Weather & 0.020 & 0.833 & 0.018 & 0.507 \\
\midrule
MSCAR & \underline{0.485} & 0.415 & \underline{0.361} & \textbf{0.918} \\
VQLTI & 0.455 & 0.458 & 0.328 & 0.905 \\
\midrule
Transformer$^{*}$ & 0.364 & \underline{0.333} & 0.308 & \underline{0.914} \\
\oursrow\textbf{DeepAM (Ours)} & \textbf{0.505} & \textbf{0.296} & \textbf{0.417} & \textbf{0.918} \\
\oursbottomrule
\end{tabular}
\caption{24 h RI detection at the operational 15.4 m/s threshold ($n{=}1642$ scored forecasts, 99 RI events). FAR is the fraction of issued alerts that do not verify. Arrows give the preferred direction; \textbf{bold} marks the best and \underline{underline} the second best result.}
\label{tab:ri-detection}
\end{table}

\begin{figure*}[t]
\centering
\includegraphics[width=\textwidth]{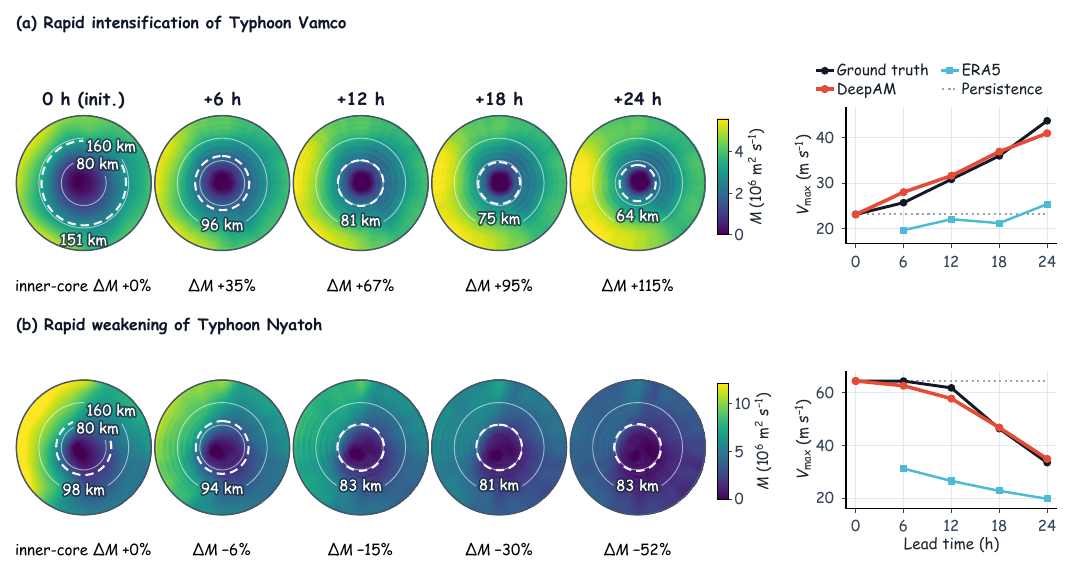}
\caption{Predicted angular-momentum evolution for two opposite regimes, (a) the rapid intensification of Typhoon Vamco initialized at 0600 UTC 10 November 2020 and (b) the rapid weakening of Typhoon Nyatoh initialized at 1800 UTC 2 December 2021. Each disc shows the 10 m slice of the predicted AAM state within 240 km of the center, north up, with thin rings at 80 and 160 km. The dashed circle marks the RMW, labeled in km and located at the parabolic peak of the 1-2-1 filtered radial profile of the azimuthal-maximum 10 m wind. Angular momentum accumulates in Vamco's contracting inner core and drains from Nyatoh's, and the intensities diagnosed from these states follow both observed changes that the ERA5-resolved vortex misses.}
\label{fig:case}
\end{figure*}

\subsection{Basin-Stratified Evaluation}

Stratifying the test set by basin leaves the ranking unchanged. DeepAM achieves the best four-lead mean intensity and structure scores in both the Western ($n{=}1374$) and the Eastern North Pacific ($n{=}868$), improving on the strongest competing method by about 9\% and 6\% in intensity while keeping structure advantages above 40\% for RMW and above 15\% for $R_{34}$ over Transformer$^{*}$.

\subsection{Sensitivity Analyses}

\textbf{Center localization.} At inference DeepAM follows a storm-center track built from forecast fields rather than from observations; its mean distance to the IBTrACS positions grows from 53 km at 6 h to 113 km at 24 h. Repeating the evaluation on the observed centers moves the intensity error by less than 2\% at every lead, with a visible difference only in the tail where the center error passes 200 km, so realistic localization error does not affect the reported comparisons.

\textbf{Upstream forcing.} Driving the same trained model with future ERA5 analyses in place of GraphCast forecasts bounds the dependence on upstream forecast quality. The four-lead mean intensity error improves by 6.0\%, the mean RMW error by 4.9\%, and the mean $R_{34}$ error by 2.2\%, so DeepAM already realizes most of the skill available under perfect forcing, and the small remaining gap will narrow as upstream forecasts improve.

\subsection{Case Study}

\textbf{Figure~\ref{fig:case}} examines the forecast state in two opposite held-out regimes. During the rapid intensification of Typhoon Vamco, the predicted angular-momentum field builds monotonically in the inner core while the wind maximum contracts at every lead from 151 to 64 km as the observed RMW shrinks from 120 to 37 km, the classic spin-up signature of inward angular-momentum transport~\cite{smith2009spinup}. The intensity derived from this state reproduces nearly 90\% of the observed intensification of more than 20 m/s, while the ERA5-resolved vortex gains less than a third of it. During the rapid weakening of Typhoon Nyatoh, the same mechanism runs in reverse: the predicted state sheds inner-core angular momentum throughout the collapse, and the intensity derived from it reproduces roughly 95\% of the observed decline of more than 30 m/s.

\section{Conclusion}

This work closes two representation gaps in data-driven TC forecasting, the missing storm-centered geometry and the missing shared physical state behind separately regressed targets. DeepAM reframes short-range TC forecasting as analysis-initialized angular-momentum-field evolution in a storm-centered cylinder, where forecast kinematics drive explicit transport, a cylindrical Transformer supplies the residual closure, and every reported quantity comes from the single evolved field. Experiments on out-of-year TCs show that this formulation lowers the 12 h intensity error by \DeepAMBestCompetingTwelveHReductionPercent\% and the mean RMW and $R_{34}$ errors by \DeepAMMeanRMWReductionPercent\% and \DeepAMMeanRThirtyFourReductionPercent\% relative to the strongest competing learning methods, and the advantage holds under rapid intensity change. The ablations trace the gains chiefly to explicit transport and the joint field-and-target objective, showing that learning in a physics-grounded state space is a practical route to mutually consistent multi-target prediction. The forecast horizon marks the present limit, since the driving fields accumulate error with lead time; better upstream forcing will extend it.

\section*{Acknowledgments}
This research work is supported by the project ``Research on Forecasting Technology of Data-Physics Hybrid-Driven Electric Power Meteorology Foundation Models for Provincial Power Grids'' (521800260013-014-ZN).

\bibliography{refs}

\clearpage
\appendix
\setcounter{secnumdepth}{2}
\renewcommand{\thesection}{\Alph{section}}
\setcounter{figure}{0}
\setcounter{table}{0}
\setcounter{equation}{0}
\renewcommand{\thetable}{S\arabic{table}}
\renewcommand{\thefigure}{S\arabic{figure}}
\renewcommand{\theequation}{S\arabic{equation}}
\twocolumn[{\centering{\Large\bf Supplementary Material}\par\vspace{1.5em}}]

This appendix derives the moving-center angular-momentum budget behind DeepAM (Section~A), writes out the tracker, forcing, integration, closure, and readout equations (Section~B), documents the data split and the closure cost (Section~C), and reports the center-localization sensitivity (Section~D) and the case studies (Section~E).

\section{Physical Derivation}

We derive the modeling equation and make its approximations explicit. Let $\mathbf{x}=\mathbf{x}_c(t)+r\mathbf{e}_r(\theta)$ on a local $f$-plane, where $\theta$ increases counter-clockwise, $\mathbf{C}=\dot{\mathbf{x}}_c$ is center translation, and $\mathbf{q}=\mathbf{u}-\mathbf{C}$ is storm-relative velocity. The Earth-relative horizontal momentum equation is
\begin{equation}
\frac{D\mathbf{u}}{Dt}+f_0\mathbf{k}\times\mathbf{u}=\mathbf{F},
\label{eq:supp-momentum}
\end{equation}
where $\mathbf{F}$ denotes all non-Coriolis accelerations. Subtracting center acceleration gives the translating-frame equation
\begin{equation}
\frac{D\mathbf q}{Dt}+f_0\mathbf k\times\mathbf q
=\mathbf F-\dot{\mathbf C}-f_0\mathbf k\times\mathbf C.
\label{eq:supp-relative-momentum}
\end{equation}
Because $D\theta/Dt=q_\theta/r$, its tangential projection is
\begin{equation}
\frac{D q_\theta}{Dt}+\frac{q_r q_\theta}{r}+f_0q_r
=F_\theta-\dot C_\theta-f_0C_r,
\label{eq:supp-tan}
\end{equation}
where $\dot C_\theta\equiv\dot{\mathbf C}\cdot\mathbf e_\theta$ and $C_r\equiv\mathbf C\cdot\mathbf e_r$; the dot is taken before projection, so it leaves the rotating component basis undifferentiated. For the storm-relative signed AAM $A_q=rq_\theta+\tfrac12f_0r^2$ and $Dr/Dt=q_r$, substitution yields
\begin{equation}
\frac{DA_q}{Dt}=rF_\theta-r\dot C_\theta-f_0rC_r.
\label{eq:supp-aam-motion}
\end{equation}
The final two terms are apparent torques induced by center acceleration and translation on the $f$-plane. DeepAM uses the cyclone-positive AAM $M=sA_q$ with $s=\operatorname{sgn}(f_0)$,
\begin{equation}
M=r v_c+\frac12|f_0|r^2,
\qquad v_c=sq_\theta.
\end{equation}
Multiplying Eq.~\eqref{eq:supp-aam-motion} by $s$ and grouping the physical and apparent torque-like contributions defines $\tau_{\rm eff}$. In the implementation, azimuth $\lambda$ increases clockwise from north, so $q_\lambda=-q_\theta$ and
\begin{equation}
 q_\lambda^M=-s\left(\frac{M}{r}-\frac12|f_0|r\right).
\label{eq:supp-qlambda}
\end{equation}
Including pressure velocity $\omega=Dp/Dt$, the Eulerian equation on the moving grid is
\begin{equation}
\left.\partial_t M\right|_{r,\lambda,p}
+q_r\partial_r M+\frac{q_\lambda}{r}\partial_\lambda M
+\omega\partial_p M=\tau_{\rm eff}.
\label{eq:supp-material}
\end{equation}
In the exact budget, $q_\lambda$ is the velocity associated with $M$. DeepAM instead drives transport with forecast storm-relative velocities $(q_r^{\rm adv},q_\lambda^{\rm adv},\omega^{\rm adv})$ and keeps Eq.~\eqref{eq:supp-qlambda} as the state-consistent inverse for the readout, giving the resolved transport operator
\begin{equation}
\mathcal{T}=-q_r^{\rm adv}\partial_r M-\frac{q_\lambda^{\rm adv}}{r}\partial_\lambda M-\omega^{\rm adv}\partial_p M.
\end{equation}
This material form of scalar transport needs no density weighting or continuity equation, which a flux-divergence form would require. Surface stress, pressure torques, diabatically driven unresolved circulation, asymmetric eddies, center-translation terms, coarse-field error, and discretization residuals can all enter $\tau_{\rm eff}$. The learned field is therefore an effective residual closure of an open, forced AAM budget, not a diagnosis of individual torques.

\section{Method Equations}

\begin{table}[t]
\centering
\small
\setlength{\tabcolsep}{4pt}
\tabrules
\begin{tabular}{@{}>{\raggedright\arraybackslash}p{0.2\columnwidth}>{\raggedright\arraybackslash}p{0.74\columnwidth}@{}}
\toprule
\textbf{Item} & \textbf{Setting} \\
\midrule
Grid & 48 radial cells over 20--500 km; 64 periodic azimuth cells; 10 m and 925/850/700/500/300/200 hPa \\
State & Cyclone-signed $M_k$ only \\
Kinematics & $(q_{r,k}^{\rm adv},q_{\lambda,k}^{\rm adv},\omega_k^{\rm adv})$ from GraphCast \\
Closure & 6 cylindrical Transformer blocks with $r\rightarrow z\rightarrow\lambda$ attention; 192 channels; 6 heads; $(2,4,1)$ patches; $24\times16\times7$ tokens \\
Integrator & 1 h forcing and closure update; two 0.5 h Strang-split semi-Lagrangian substeps; outputs at 6/12/18/24 h \\
Optimizer & AdamW~\cite{loshchilov2019adamw}; weight decay $10^{-5}$; batch size 6 \\
\bottomrule
\end{tabular}
\caption{Grid, closure, and integration settings of DeepAM.}
\label{tab:supp-configuration}
\end{table}

\begin{table}[t]
\centering
\small
\setlength{\tabcolsep}{6pt}
\tabrules
\begin{tabular}{@{}lrrc@{}}
\toprule
\textbf{Split} & \textbf{Initializations} & \textbf{TCs} & \textbf{Years} \\
\midrule
Training & 46,324 & 1,608 & 1980--2017 \\
Validation & 2,648 & 102 & 2018--2019 \\
Test & 2,242 & 102 & 2020--2022 \\
\bottomrule
\end{tabular}
\caption{Chronological data split. Initializations count forecast start times, and TCs count distinct cyclones.}
\label{tab:supp-dataset}
\end{table}

\subsection{Forecast-Field Tracker}

We adapt classical spherical feature tracking~\cite{hodges1994tracking,hodges1995sphere} and the MSLP-minimum tracker used in Pangu-Weather's TC evaluation~\cite{bi2023pangu} to GraphCast forecast fields. The latest center and motion available at $t_0$ initialize the procedure; no future best-track center is used. For each positive 6 h lead $k$, linear extrapolation from the available track history gives a search center $\widetilde{\mathbf x}_k$. A $5\times5$ minimum filter identifies local MSLP minima within 445 km of $\widetilde{\mathbf x}_k$, and a 278 km neighborhood is used for meteorological validation. For a candidate $\mathbf x$, let $d(\mathbf x,\widetilde{\mathbf x}_k)$ be the Haversine distance and let $s=1$ for latitude $\phi\geq0$ and $s=-1$ otherwise. The mandatory vortex condition is
\begin{equation}
\max_{d(\mathbf y,\mathbf x)\leq278\,{\rm km}}
s\,\zeta_{850}(\mathbf y)>5\times10^{-5}\ {\rm s}^{-1}.
\end{equation}
When a land mask marks the candidate as terrestrial, the maximum 10 m wind in the same neighborhood must also exceed 8 m s$^{-1}$. Among the candidates that pass, the tracker minimizes
\begin{equation}
J_{\rm trk}(\mathbf x)=p_{\rm msl}(\mathbf x)
+2\ {\rm Pa\,km}^{-1}\,d(\mathbf x,\widetilde{\mathbf x}_k).
\end{equation}
This fixed pressure--motion score discourages jumps to neighboring lows and involves no learning or test labels. If no candidate passes, the tracker returns $\widetilde{\mathbf x}_k$ as a motion fallback and keeps the sample. Longitude is normalized across the date line. Center translation $\mathbf C$ is estimated by finite differences of the tracked sequence, with one-sided differences at the endpoints.

\begin{table*}[t]
\centering
\footnotesize
\setlength{\tabcolsep}{4.2pt}
\tabrules
\begin{tabular}{@{}l rrrrrr c ccc@{}}
\toprule
& \multicolumn{6}{c}{\textbf{Tracker error against IBTrACS}} & & \multicolumn{3}{c}{\textbf{Oracle-center benefit}} \\
\cmidrule(lr){2-7}\cmidrule(l){9-11}
\textbf{Lead} & \textbf{Mean} & \textbf{Median} & \textbf{P90} & $>$\textbf{100 km} & $>$\textbf{200 km} & \textbf{Fallback} & \hspace{6pt} & $\boldsymbol{\Delta V_{\max}}$ & $\boldsymbol{\Delta}$\textbf{RMW} & $\boldsymbol{\Delta R_{34}}$ \\
& (km) & (km) & (km) & (\%) & (\%) & ($n$) & & (m/s) & (km) & (km) \\
\midrule
6 h & 53.4 & 40.0 & 102.5 & 10.6 & 1.8 & 27 & & 0.00 [$-$0.07, 0.07] & $-$0.65 [$-$2.95, 1.64] & 0.93 \\
12 h & 68.3 & 45.3 & 129.1 & 15.3 & 4.9 & 43 & & 0.03 [$-$0.06, 0.11] & 0.67 [$-$1.29, 2.63] & $-$0.08 \\
18 h & 87.6 & 53.2 & 164.2 & 20.1 & 7.9 & 55 & & 0.00 [$-$0.11, 0.10] & $-$0.82 [$-$2.90, 1.29] & $-$0.40 \\
24 h & 113.4 & 60.2 & 228.6 & 26.1 & 11.3 & 77 & & 0.06 [$-$0.09, 0.21] & $-$0.40 [$-$2.61, 1.80] & $-$1.48 \\
\bottomrule
\end{tabular}
\caption{Center localization sensitivity. Left: great-circle error of the forecast-field tracker against IBTrACS over all 2242 test initializations per lead, with the shares above 100 and 200 km and the motion-extrapolation fallbacks. Right: MAE change on forecasts with valid labels when observed centers replace tracked ones; positive values favor observed centers, and brackets give bootstrap 95\% confidence intervals.}
\label{tab:supp-track}
\end{table*}

\begin{figure*}[t]
\centering
\includegraphics[width=0.98\textwidth]{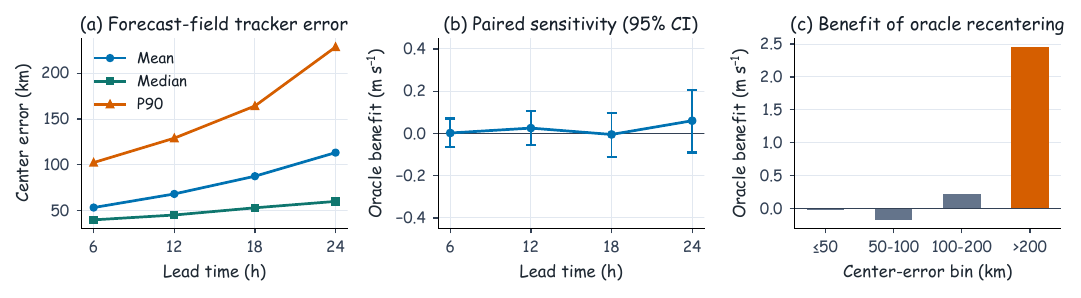}
\caption{Center localization sensitivity. (a) Tracker error against IBTrACS by lead. (b) Tracked-minus-oracle intensity MAE with bootstrap 95\% confidence intervals. (c) Oracle benefit by center-error bin, material only beyond 200 km.}
\label{fig:supp-tracking}
\end{figure*}

\subsection{State, Forcing, and Time Integration}

At $t_0$, the tracked center sequence and its translation are used to sample ERA5; center motion is subtracted from the winds before they are interpolated to a 500 km storm-centered cylinder and converted to $M_0$. The same $f_0$ is used throughout a 24 h forecast. ERA5 supplies $M_{-6}$ and $M_0$ as well as the left-endpoint kinematics $A_0^{\rm ERA5}$ and field context $E_{{\rm field},0}^{\rm ERA5}$, and the fixed history residual is
\begin{equation}
\tau_0=\frac{M_0-M_{-6}}{6\,\mathrm{h}}-\mathcal{T}(M_0;A_0^{\rm ERA5}).
\end{equation}
The ERA5 fields defining $M_{-6}$, $M_0$, and $A_0^{\rm ERA5}$ are available at or before $t_0$, and their storm-relative transform uses the forecast-derived center motion, so no future ERA5 analysis or IBTrACS label enters the state history or $\tau_0$.

GraphCast supplies forecast fields at 6, 12, 18, and 24 h. Together with the ERA5 0 h frame, the forcing endpoints are
\begin{equation}
\begin{aligned}
&(A_0^{\rm ERA5},E_{{\rm field},0}^{\rm ERA5}),\
(A_6^{\rm GC},E_{{\rm field},6}^{\rm GC}),\\
&\ldots,\ (A_{24}^{\rm GC},E_{{\rm field},24}^{\rm GC}).
\end{aligned}
\end{equation}
For each 1 h outer interval, these endpoints are linearly interpolated to the interval midpoint. For $0\leq t\leq6$ h and either $F=A$ or $F=E_{\rm field}$,
\begin{equation}
F(t)=\left(1-\frac{t}{6\,\mathrm{h}}\right)F_0^{\rm ERA5}
+\frac{t}{6\,\mathrm{h}}F_6^{\rm GC},
\label{eq:supp-left-endpoint}
\end{equation}
so the first interval starts from the ERA5-derived state $M_0$ and the ERA5 0 h forcing frame instead of holding the 6 h GraphCast field constant over 0--6 h.

At each interpolated time, forecast $u$, $v$, and $\omega$ are sampled at the tracked centers, transformed to storm-relative coordinates after subtracting the tracked center motion, and organized as
\begin{equation}
\begin{aligned}
A_k&=(q_{r,k}^{\rm adv},q_{\lambda,k}^{\rm adv},\omega_k^{\rm adv}),\\
T_k&=\mathcal{T}(M_k;A_k),\qquad
\widehat{\tau}_k=\mathcal{C}_\phi(M_k,\tau_0,E_k).
\end{aligned}
\label{eq:supp-rolling}
\end{equation}
Only $M$ is prognostic. The triplet $A_k$ is an external field used only by the transport operator, and $q_{\lambda,k}^{M}$ is reconstructed from $M_k$ only for wind diagnosis. The environment is decomposed as $E_k=\{E_{{\rm field},k},c_{{\rm meta},k}\}$. The field component contains winds at 850, 500, and 200 hPa; specific humidity at 700 hPa; temperature at 500 hPa; MSLP and SST; relative humidity at 850, 700, and 600 hPa; 200 hPa divergence; 500 hPa pressure velocity; and geopotential at 850, 700, 500, and 200 hPa. GraphCast does not forecast SST, so its frames use 2 m temperature as the SST proxy. Global fields are bilinearly interpolated onto the cylinder. The 24 storm-context channels $c_{{\rm meta},k}$ are the $t_0$ intensity, the intensity change rates over the preceding 6 and 24 h, and the peak intensity so far; the 200--850 hPa vertical wind shear magnitude, updated at each forcing time; the $t_0$ latitude and the sine and cosine of the $t_0$ longitude; the sine and cosine of the day of year; the latitude and longitude translation rates over the preceding 6 and 24 h; a six-basin one-hot code (NA, EP, WP, NI, SI, SP); and four $t_0$ best-track structure channels. The structure channels are the RMW, replaced by a Willoughby estimate~\cite{willoughby2006rmw} when unreported, a flag marking whether the RMW was reported, the mean $R_{34}$ over the available quadrants, and the tangential-wind profile these values imply, a modified Rankine vortex whose outer decay exponent makes the wind fall to 17.5 m s$^{-1}$ at $R_{34}$. The profile varies with radius; every other storm-context channel is uniform over the cylinder.

The residual $\widehat{\tau}_k$ is re-estimated at the midpoint of every 1 h outer interval, while $\tau_0$ stays fixed. With inner step $h=0.5$ h and the midpoint values $(A_k,E_k)$ held fixed within the outer interval, the model applies the Strang splitting~\cite{strang1968splitting}
\begin{equation}
\begin{aligned}
M^{(a)}&=M^n+\tfrac{h}{2}\widehat{\tau}_k,\\
M^{(b)}&=\operatorname{SL}(M^{(a)};A_k),\\
M^{n+1}&=M^{(b)}+\tfrac{h}{2}\widehat{\tau}_k,
\end{aligned}
\label{eq:supp-strang}
\end{equation}
twice per outer interval, so a 6 h forecast contains six closure evaluations and twelve transport substeps. The semi-Lagrangian operator~\cite{staniforth1991semilagrangian} $\operatorname{SL}$ traces the material-pressure departure point backward along $(q_r^{\rm adv},q_\lambda^{\rm adv}/r,\omega^{\rm adv})$, wraps $\lambda$ periodically, clips radial and pressure departures to the represented domain, and trilinearly interpolates $M$ at the departure point. The 10 m surface layer has no vertical departure.

\subsection{Closure, Readout, and Objective}

Table~\ref{tab:supp-configuration} lists the grid and the closure architecture. The residual tendency is bounded and gated as
\begin{equation}
\begin{aligned}
\tau_k^{\rm raw}&=b_z\tanh\!\left(h_\phi(M_k,\tau_0,E_k)/b_z\right),\\
g_k&=\sigma\!\left(W_g[M_k\Vert\tau_0\Vert E_k]+b_g\right),\\
\widehat{\tau}_k&=g_k\odot\tau_k^{\rm raw},
\end{aligned}
\label{eq:supp-bounded-closure}
\end{equation}
where $b_z$ is a fixed bound for vertical level $z$ estimated from training-period tendencies, and the spatial sigmoid gate multiplicatively modulates the bounded residual.

At 10 m the readout reconstructs the Earth-relative wind
\begin{equation}
\mathbf u_{10}^{\rm earth}=q_r^{\rm adv}\mathbf e_r+q_\lambda^M\mathbf e_\lambda+\mathbf C.
\end{equation}
$V_{\max}$ is the spatial maximum of $\|\mathbf u_{10}^{\rm earth}\|$, RMW is the corresponding radius, and each $R_{34}$ is the outermost total-wind 17.5 m s$^{-1}$ contour radius in its quadrant. All reported errors use these hard definitions. Mean $R_{34}$ MAE averages the absolute errors over the quadrant labels available at each lead.

The objective combines field and target supervision,
\begin{equation}
\begin{aligned}
\mathcal{L}=\sum_{\Delta}\alpha_\Delta\bigl(
&\lambda_M\mathcal{L}_{\rm field}+\lambda_V\mathcal{L}_{V_{\max}}\\
&+\lambda_R\mathcal{L}_{\rm RMW}+\lambda_{34}\mathcal{L}_{R_{34}}\bigr),
\end{aligned}
\end{equation}
where $\mathcal{L}_{\rm field}$ is the relative error of the predicted state against the ERA5-derived AAM field and the target terms are masked L1 losses against IBTrACS. The ERA5-derived $M(t_0+\Delta)$ is a training-only spatial supervision target, sampled about the forecast-derived tracked centers, and is never an inference-time input. IBTrACS supplies $V_{\max}$, RMW, and the available quadrant $R_{34}$ labels at $t_0+\Delta$, anchoring readout amplitude and size.

\begin{table*}[t]
\centering
\footnotesize
\setlength{\tabcolsep}{5pt}
\tabrules
\begin{tabular}{@{}lll rr rr rrr@{}}
\toprule
& & & \multicolumn{2}{c}{\textbf{24 h $\boldsymbol{\Delta V_{\max}}$ (m/s)}} & \multicolumn{2}{c}{\textbf{$\boldsymbol{V_{\max}}$ MAE (m/s)}} & \multicolumn{3}{c}{\textbf{24 h structure error (km)}} \\
\cmidrule(lr){4-5}\cmidrule(lr){6-7}\cmidrule(l){8-10}
\textbf{Case} & \textbf{Basin} & \textbf{Role} & \textbf{Obs.} & \textbf{Pred.} & \textbf{DeepAM} & \textbf{ERA5} & \textbf{RMW} & $\boldsymbol{R_{34}}$ & $\boldsymbol{D_{34}}$ \\
\midrule
Genevieve (2020) & EP & rapid intensification & $+20.6$ & $+21.0$ & 1.84 & 15.55 & 27.2 & 26.1 & 22.5 \\
Vamco (2020) & WP & rapid intensification & $+20.6$ & $+17.9$ & 1.69 & 11.98 & 18.0 & 54.0 & 24.7 \\
Nyatoh (2021) & WP & rapid weakening & $-30.9$ & $-29.5$ & 1.91 & 26.38 & 38.0 & 16.5 & 12.2 \\
Kujira (2020) & WP & high asymmetry & $+10.3$ & $+6.7$ & 3.25 & 7.10 & 28.7 & 17.4 & 9.9 \\
Olaf (2021) & EP & accurate intensity and structure & $+10.3$ & $+6.5$ & 2.40 & 18.73 & 18.0 & 11.4 & 5.0 \\
\bottomrule
\end{tabular}
\caption{Case studies: observed and predicted 24 h intensity change, four-lead intensity MAE of DeepAM and the ERA5-resolved vortex, and 24 h structure errors. $D_{34}$ is the mean absolute departure of the four quadrant $R_{34}$ from their mean. Structure errors use the hard readout of Section~B; Figure~5 of the main paper instead marks the RMW at the filtered wind peak.}
\label{tab:supp-cases}
\end{table*}

\section{Data and Cost}

\textbf{Data.} The benchmark uses IBTrACS~\cite{knapp2010ibtracs}, ERA5~\cite{hersbach2020era5}, and GraphCast~\cite{lam2023graphcast}. Table~\ref{tab:supp-dataset} gives the chronological split: training on 1980--2017, validation and model selection on 2018--2019, and testing on 2020--2022. A sample is one initialization time together with its 6--24 h target times, so consecutive initializations of the same storm contribute separate samples. The test set contains \LabelTestSamples{} initializations, \LabelTestBasinWPSamples{} in the Western and \LabelTestBasinEPSamples{} in the Eastern North Pacific. At 24 h, intensity is valid for \LabelTestVmaxTwentyFour{} cases, RMW for \LabelTestRMWTwentyFour{}, at least one $R_{34}$ quadrant for \LabelTestRThirtyFourTwentyFour{}, and all four quadrants for \LabelTestRThirtyFourFourQuadrantTwentyFour{}. Labels come from the IBTrACS \texttt{USA\_WIND}, \texttt{USA\_RMW}, and \texttt{USA\_R34} columns and carry the reporting uncertainty of operational best-track archives~\cite{landsea2013besttrack}. Native units are converted once to m s$^{-1}$ and km, missing values stay masked, and no agency identifier or future label enters the model.

\textbf{Closure cost.} The cylindrical closure has 4,529,680 trainable parameters and $24\times16\times7=2688$ tokens. Restricting each block to radial, vertical, and periodic-azimuth attention reduces the attended token pairs from $2688^2=7{,}225{,}344$ to $2688\times(24+7+16)=126{,}336$ per block. Counted at batch size 1 with two FLOPs per multiply--accumulate, one closure evaluation costs 24.75 GFLOPs, 24.37 of which are spent in the six Transformer blocks and the rest in the patch embedding and output heads. With one evaluation per hour, a forecast accumulates 148.5, 297.0, 445.5, and 594.0 GFLOPs by 6, 12, 18, and 24 h.

\textbf{Code.} \url{https://github.com/USTC-AI4EEE/DeepAM}

\section{Center Localization Sensitivity}

At inference DeepAM follows centers tracked in the forecast fields. Table~\ref{tab:supp-track} and Figure~\ref{fig:supp-tracking} report their great-circle error against IBTrACS and a paired re-centering experiment that evaluates the same trained model once with tracked and once with observed IBTrACS centers. At every lead the intensity difference stays within 0.06 m/s and the RMW and $R_{34}$ differences within 1.5 km, and all intensity and RMW confidence intervals cover zero. Stratifying by center error shows a material oracle benefit only beyond 200 km, a stratum that grows from about two percent of forecasts at 6 h to about eleven percent at 24 h.

\section{Case Studies}

Table~\ref{tab:supp-cases} summarizes the five case studies used for state-level inspection, including the Vamco and Nyatoh cases shown in Figure~\ref{fig:case}. They were selected from the held-out predictions to cover rapid intensification, rapid weakening, high gale-radius asymmetry, and a case with accurate intensity and structure. For every case, the exported semi-Lagrangian transport and learned-residual increments recover the predicted state with a maximum relative $\ell_2$ discrepancy below $3\times10^{-6}$, so the per-case budgets decompose the actual model computation. Across the five cases the four-lead intensity MAE of DeepAM ranges from 1.69 to 3.25 m/s, whereas the ERA5-resolved vortex, read out in the same way from the ERA5-derived AAM field, misses the observed intensity by 7.10 to 26.38 m/s.

\end{document}